\documentclass[letterpaper, 10 pt, conference]{ieeeconf}
\IEEEoverridecommandlockouts
\newif\ifanonymous
\newcommand\anonymise[2][\emph{redacted for review}]{\ifanonymous#1\else#2\fi}

\usepackage[british]{babel}
\usepackage[T1]{fontenc}
\usepackage{cite}
\usepackage{tikz}
\usepackage{amsmath}
\usepackage{amsfonts}
\usepackage{graphicx}
\usepackage{subcaption}
\usepackage{booktabs}
\usepackage{multirow}
\usepackage{stfloats}
\usepackage[colorlinks=true, allcolors=blue]{hyperref}

\usetikzlibrary{arrows, arrows.meta, calc, decorations.markings, decorations.pathreplacing, fit, positioning, shapes}

\DeclareMathOperator{\sign}{sign}

\addto\extrasbritish{%
}

\title{Hierarchical Central Pattern Generators for Zero-Shot Multi-Task Transfer of Evolved Morphologies and Controllers}
\ifanonymous
 \author{A. Nonymous}
\else
 \author{Kevin Godin-Dubois%
 \and
 Anna V. Kononova%
 \and
 Anil Yaman%
 }
\fi

\newenvironment{localtoimage}[3][]{%
 \node (I) [inner sep=0pt] {\includegraphics[#3]{#2}};%
 \begin{localto}[#1]{I}%
}{%
 \end{localto}%
}
\newenvironment{localto}[2][]{
 \path let \p1=(#2.center), \p2=(#2.north), \p3=(#2.east) in coordinate (#2X) at (\x3-\x1,0) coordinate (#2Y) at (0,\y2-\y1);
 \begin{scope}[x={(#2X)}, y={(#2Y)}, shift={(#2.center)},#1]
}{
 \end{scope}
}

\def\abcpg{$\alpha\beta$-CPG}

\begin{document}
\bstctlcite{IEEEexample:BSTcontrol}

\maketitle
\thispagestyle{empty}
\pagestyle{empty}

\begin{abstract}
The co-design of morphologies and controllers is a computationally costly problem which, in Evolutionary Robotics, usually leads to single-task optimisation, typically forward locomotion, with little possibility of generalisation.
In this work, we build a general-purpose architecture, based on Central Pattern Generators (CPG), enabling robots with \emph{symmetrical} morphology to complete a collection of more complex tasks, ranging from following paths to carrying objects.
Our three-layer architecture uses a low-level CPG for direct actuation, modulated by an \abcpg{} that receives rotational and velocity commands from a high-level policy (task-specific, robot-agnostic).
This zero-shot transfer capacity is tested on different combinations of morphological and behavioural features, for \emph{evolved} morphologies, as well as a two prominent morphologies from the literature (Gymnasium ant and Unitree Go1).
Results demonstrate the robustness of the approach and its applicability to a wide range of robots with stable posture and bilateral symmetry.
Furthermore, by relying on an open-loop controller, this approach may help mitigate the reality gap caused by low-accuracy actuators, thereby facilitating the transfer of evolved controllers to the real world.
By combining an \abcpg{} and a simple camera pipeline, a modular robot was able to engage in an interactive ball-passing game with a human participant, a first in real-world Evolutionary Robotics.
Summary video is available at \anonymise{\url{https://youtu.be/Ms0vFOrgaI0}}.
\end{abstract}

\section{Introduction}

Generalisation of training results to unseen conditions is a long-standing problem faced by numerous research fields from Robotics \cite{Hu2023} to Reinforcement Learning (RL) \cite{Kirk2023} and Evolutionary Robotics (ER).
The problem is further compounded, in this latter case, by the co-design of morphologies and controllers.
While this makes it possible to discover and leverage unexpected forms of embodied intelligence \cite{Doncieux2015}, the process is computationally costly, even more so than for abstract agents or robots with fixed morphologies.

In one of the field's seminal papers \cite{Sims1994a}, the authors evolved both robots' bodies and brains to perform various tasks (swimming, walking, jumping or following).
However, each evolutionary trajectory led to robots exhibiting one behaviour, with no transfer to other conditions or tasks.
Here, we adopt the terminology of \cite{Kroemer2021}, where different instances of a problem (e.g., opening a specific door, while learning to open any door) are referred to as a \emph{task} and a \emph{task family}, respectively.
Using this definition, one can see that ER is dominated by the ``one-robot–one-task'' paradigm \cite{Wang2025a}.

In \cite{Cheney2013}, for instance, voxel-based robots are evolved to locomote forward with fitness based on displacement weighted by the number of expressed blocks.
A more complex case is illustrated by \cite{Strgar2025}, where robots have to develop phototaxis while driven by a universal controller (pre-trained on many morphologies) with zero-shot and few-shot evolution.
Multi-task training is partly addressed in \cite{Lessin2014}, through the ESP system (Encapsulation, Syllabus, Pandemonium) where robots co-evolve morphological features and skills, with the latter forming a library of modular, pre-determined capacities such as turning left/right, moving forward or striking.
Similarly, both ER \cite{Triebold2024} and RL \cite{Bohlinger2025} have investigated morphology-agnostic controllers.
As further illustrated by Co-Design Gym \cite{Newatia2026}, many researchers have embraced the single-task paradigm.

While there are instances of transferring robots from one task to another, this usually came with strong limitations.
In Deep Evolutionary Reinforcement Learning \cite{Gupta2021}, morphologies are evolved and controllers trained, via RL, for 5 million interactions, in multiple conditions (flat terrain, variable terrain and box-pushing) before evaluation in eight held-out tasks.
However, as controllers are retrained from scratch, only the robots' body plans are zero-shot transferred.
Another case is PreCo \cite{Wang2023b}, where a universal design-and-control policy is pretrained on many instances of a task set and used to generate full robots that can transfer to unseen, albeit similar, tasks with and without fine-tuning.
While the zero-shot performance is higher than that of the baselines, this is only tested on simulated robots in relatively controlled settings.
Conversely, fixed morphologies reach impressive generalisation capabilities whether by being robust to environmental variations (e.g., hiking across the Alps \cite{Miki2022}), or by building skill libraries for real-world high-level tasks such as traversing composite terrains \cite{Hoeller2024} or playing soccer \cite{Haarnoja2024}.

In this work, we address a combination of the problems previously outlined, namely morphological evolution with many-task capabilities in simulation and hardware.
Specifically our contributions are the following:
\begin{itemize}
 \item We extend \cite{Lan2021} into a CPG-based hierarchical architecture composed of a low-level controller, high-level policy and interface layer.
 \item We demonstrate that an evolved morphology can perform a range of tasks solely by leveraging its capacity to move forward.
 \item We identify that morphological symmetry is necessary and forward locomotion training sufficient for reliable transfer of both morphology and low-level controller.
 \item We validate this transfer by deploying onto two hardware platforms with manual and automated control.
\end{itemize}

In \autoref{sec:methods}, we introduce the evolutionary optimisation process and the proposed hierarchical controller architecture, and in \autoref{sec:transfer} we report results on transfer capabilities.
\autoref{sec:generalisation} investigates the constraints necessary for this architecture to work, \autoref{sec:hardware} demonstrates its hardware viability, and \autoref{sec:conclusion} concludes with limitations and future work.
Code is available at \anonymise{\url{https://github.com/kgd-al/apets-ariel}}.

\section{Methods}
\label{sec:methods}

\begin{figure*}[!b]
 \centering
 \includegraphics[width=\textwidth]{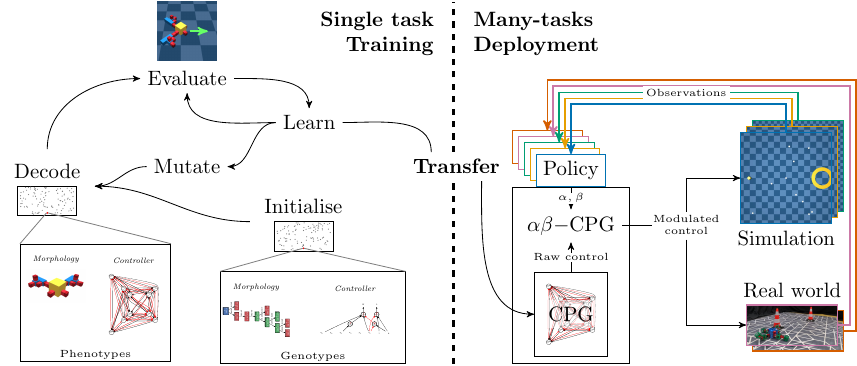}
 \caption{Overview of the evolutionary training and subsequent deployment. First, random genotypes are generated before being decoded into phenotypes. The resulting morphology-controller pairs are evaluated in a directed locomotion task and the latter are further refined through learning. Mutations then perturb the genotypes, which are decoded in turn. Following the evolutionary training procedure, morphologies and (learnt) controller are reused \emph{as-is} to perform various tasks by augmenting the latter with a generic \abcpg{} interface and task-specific policy (shared across morphologies).}
 \label{fig:system}
\end{figure*}

This work leverages the Triangle of Life approach \cite{Eiben2013} through the evolution of robots' morphologies and controllers, complemented by inner-loop learning, as summarized by the left-hand side of \autoref{fig:system}.
In the following section, we briefly introduce the specific components of our training process as well as our hierarchical CPG architecture.

\subsection{Evolutionary Training}

The robots used here are derived from the ARIEL \cite{DiMatteo2026} platform for Evolutionary Robotics, which relies on three types of modules: actuators (hinges), structural blocks (bricks) and a central controller (core).
These modules can then be combined, through morphological optimisation, to produce a wide range of shapes suited to the task at hand.
The reduced number of atomic blocks allows them to be translated into hardware, with 3D-printed bricks, SER0019 actuators and a Raspberry Pi 4 for generic computation and position control.

We employ the Non-dominated Sorting Genetic Algorithm II (NSGA-II, \cite{Deb2002}) for the co-optimisation process.
An individual's genotype is composed of: a tree representation for the morphology, and Compositional Pattern Producing Network \cite{Stanley2007a} for the controller.

The former directly encodes the resulting robot morphology, which is then translated into MuJoCo \cite{Todorov2012} specifications for physical simulation.
As detailed later, our hierarchical control scheme relies heavily on symmetry, which we enforce at this level by encoding only the right half of the robot before applying bilateral mirroring.
Morphologies with any form of self-collision, either from the tree encoding itself or the application of symmetry, are assigned a fitness value of $-\infty$ and removed from the population.

Once a morphology is decoded, the controller is derived from the physical position of every hinge, in conjunction with the genotype's second component: the CPPN.
Succinctly put, these act as evolvable $\mathbb{R}^m \to \mathbb{R}^n$ functions.
Here, $m = 6$, as they receive two Cartesian coordinates as input, and $n = 2$, with one output providing the (real-valued) weight of a given connection and the other defining whether to enable or disable said connection.
Thus, for every actuator at position $p_i$ we first query $CPPN_0(p_i, p_i) = w_{ii}$ to obtain each corresponding CPG's internal weight.
Then for every relevant pair, at positions $p_i,p_j$, we start by testing for the existence of a connection between nodes $i$ and $j$ via $CPPN_1(p_i,p_j)$ before querying for the weight via $CPPN_0(p_i, p_j) = w_{ij}$.

Usual practice for such Central Pattern Generators \cite{VanDiggelen2024} is to assign $w_{ij} = -w_{ji}$, however, to also enforce symmetry at the behavioural level we impose additional constraints.
First, all $n$ CPGs are sorted according to their physical positions to form a palindrome along the $y$ axis (with ties broken along $x$, then $z$).
We then define that $w_{ii} = w_{kk}, w_{ij} = w_{kl}, w_{ik} = w_{ki} = 0$, with $k=n-i, l=n-j$.
In addition to ensuring control-level symmetry, this also reduces the parameter space from $n * (n-1) / 2$ to $n^2 / 4$.

Fully decoded individuals are then evaluated for 10 s on a simple forward locomotion task with penalties for vertical displacement.
The CPGs weights are then subjected to 100 steps of learning through RevDEknn \cite{Luo2022}, in the same conditions.
In addition to performance-based fitness, a secondary objective is optimised, namely novelty \cite{Lehman2011a}.
Individuals are represented in $[0,1]^9$ through descriptors of their morphologies, adapted from \cite{Miras2018a}, and their forward and vertical velocities.
Each vector is then compared to an archive, kept across generations, for average distance to its 15 nearest neighbours which directly translates into its novelty score.
Additionally, the 2\% most novel individuals are added to the archive for later comparison (5\% for the first generation).
Selection is performed according to the NSGA-II algorithm based on the competing objectives of performance and novelty.
Offspring are generated by crossover ($p=0.8$) or direct mutation.
In the former case, additional mutation can occur ($p = 0.8$, repeated).
In both cases, either the morphology or the controller (50/50 split) is altered, using usual operators to add, remove or modify nodes in the corresponding genotype.
Note that, here, the evolutionary process is purely Darwinian: the learnt weights of the CPG network are not transmitted from ancestors to descendants, only the encoding for the initial wiring.

\subsection{\texorpdfstring{\abcpg}{AB-CPG}}
\label{sec:cpgs}

While the previous section described a complex, but relatively conventional evolutionary process, the main contribution of this work lies in using its results to transfer, without further processing, to additional, unseen tasks.
This approach builds upon previous work \cite{Lan2021}, in which the authors modulated a robot's motor outputs so that it could follow another robot.
As detailed on the right-hand side of \autoref{fig:system}, we consider a CPG network with $n$ nodes, trained solely for forward locomotion, and transform its raw motor control $c(i)_{i=1}^n$ into its modulated form $\hat c(i)_{i=1}^n$ via:
\begin{align}
    s_l(i) &= \begin{cases}
          (1 - |\alpha|) ^ p & \text{if } \alpha\ side(i)\ \sign(\beta) > 0 \\
          1 & \text{otherwise}
      \end{cases} \nonumber\\
    s_v(i) &= \begin{cases}
          -1 & \text{if } vert(i) \land \beta < 0 \\
           1 & \text{otherwise}
      \end{cases} \nonumber \\
 \hat c(i) &= c(i)\ s_l(i)\ s_v(i)\ |\beta| ^ p
\end{align}

where $\alpha \in [-1,1]$ and $\beta \in [-1,1]$ are the control parameters while $p=1$ is the scaling power.
$side(i) \in \{-1,+1\}$ defines whether a hinge is on the right or left side and $vert(i)$ whether it is horizontal or vertical.
This generic form of modulation relies only on hinges being either on the left or right side of a robot's axis of symmetry.
A modulated CPG, hereafter referred to as an \abcpg{}, behaves unimpeded when its control parameters are set to $\alpha=0, \beta=1$.
Setting $\alpha$ to non-zero values will cause hinges on one side to become proportionally less activated, up to a complete stop at $|\alpha|=1$.
Owing to the locomotion properties of this morphological space, the robot consequently turns towards the side with less active hinges, allowing it to rotate without explicitly being trained to do so or modifying its controller.
The second control parameter, $\beta$, controls the amplitude of all control signals and, for some combinations of morphology and controller, additionally allows for backward locomotion with $-1 \leq \beta < 0$.

The modulation capabilities of the \abcpg{} allow us to map an n-dimensional control space onto two more intuitive control parameters: rotation and speed.
This simplification can then be leveraged by a higher-level controller to perform a range of tasks, as detailed in the following section.

\begin{figure*}
 \def\shuttlerun{
  \draw (-.8, -.2) -- (+.8, -.2);
  \draw (+.8, +.2) -- (-.8, +.2);
 }
 \def\circlep{\draw (190:.6) arc (190:530:.6);}
 \def\circlem{\draw (170:.6) arc (170:-170:.6);}
 \def\foep{
  \draw (-.8, .2) to [out=60, in=120, looseness=2] (-.05, .2);
  \draw (.05, -.2) to [out=300, in=240, looseness=2] (.8, -.2);
  \draw (.8, +.2) to [out=120, in=60, looseness=2] (.05, +.2);
  \draw (-.05, -.2) to [out=240, in=300, looseness=2] (-.8, -.2);
 }
 \def\foem{
  \draw  (-.8, -.2) to [out=300, in=240, looseness=2] (-.05, -.2);
  \draw (.05, +.2) to [out=60, in=120, looseness=2] (.8, +.2);
  \draw (.8, -.2) to [out=240, in=300, looseness=2] (.05, -.2);
  \draw (-.05, .2) to [out=120, in=60, looseness=2] (-.8, .2);
 }
 \def\fetch{
  \draw [thin] (-.7, 0) -- (-.1, 0) (.1, 0) -- (.55, 0);
  \foreach \a/\l in {115/.7, 136/1, 150/.7, 186/1.1, 206.5/1.7, 212/.65, 230/.65, 249/.8, 252/.75} {
   \draw [thin, {Stealth[harpoon, swap]}-{Stealth[harpoon, swap]}] (.8, 0) ++(\a:.25) -- ++(\a:\l-.25);
  }
 }
 \def\obstacles{
  \draw (-.75, 0) -- (-.55, 0);
  \draw (-.1, 0) -- (.3, 0);
  \foreach \y in {-1, 1} {
   \draw [dotted, -] (-.55, \y*.1) to [out=\y*90, in=\y*90, looseness=3] (-.3, \y*.3) to [out=-90*\y, in=180] (-.1, 0);
   \draw [dotted] (.3, \y*.1) to [out=\y*90, in=\y*90, looseness=4] (.8, \y*.1);
  }
 }
 \def\carrying{\draw (-.7, 0) -- (.7, 0);}
 \def\parking{
  \foreach \i in {-3, -1, 1, 3} {
   \foreach \j in {-1, 1} {
    \pgfmathsetmacro{\finalx}{.2*\i}
    \pgfmathsetmacro{\finaly}{.6*\j}
    \pgfmathsetmacro{\midx}{1.25*\finalx}
    \pgfmathsetmacro{\midy}{\finaly / 3}
    \pgfmathsetmacro{\s}{sign(\i)}
    \draw [thin, postaction={decorate, arrows={-}, decoration={
      markings, mark=between positions .25cm and 1.0 step .2cm with
      {\arrow{Stealth[length=1mm, width=1mm]}}
     }}, -] (.1*\s, 0) to [out=90+\s*90, in=90+\s*90] (\midx, \midy);
    \draw [thin, postaction={decorate, arrows={-}, decoration={
      markings, mark=between positions .25cm and 1.0 step .2cm with
      {\arrowreversed{Stealth[length=1mm, width=1mm]}}
     }}, -] (\midx, \midy) to [out=90+\s*90, in=\s*90] (\finalx, \finaly);
   }
  }
 }

 \tikzset{trajectory/.style={draw=green!60!white, ->, >=stealth', ultra thick}}
 \foreach \t/\l/\cmd in {
    shuttlerun/Shuttlerun/\shuttlerun, circle+/Circle (CCW)/\circlep, circle-/Circle (CW)/\circlem,
    figure8+/Figure-of-8 (CCW)/\foep, figure8-/Figure-of-8 (CW)/\foem,
    fetch/Fetch/\fetch, obstacles/Obstacles/\obstacles, carrying/Carrying/\carrying, parking/Parking/\parking} {
   \begin{subfigure}{.19\textwidth}
    \begin{tikzpicture}[every path/.style={trajectory}]
     \begin{localtoimage}{annexes/tasks/\t}{width=\textwidth}
      \cmd
     \end{localtoimage}
    \end{tikzpicture}
    \caption{\l}
    \label{fig:tasks:\t}
    \vspace{.5\baselineskip}
   \end{subfigure}
 }
 \begin{subfigure}[b]{.19\textwidth}
  \begin{tikzpicture}[y=-.5 cm]
   \path (-.75, 6);
   \node (n) at (0, 0) [draw, diamond, fill=yellow] {}; \node [right=0 of n, anchor=west] {Robot start};
   \node (n) at (0, 1) [circle, fill=red] {}; \node [right=0 of n, anchor=west] {Next checkpoint};
   \node (n) at (0, 2) [circle, fill=gray] {}; \node [right=0 of n, anchor=west] {Checkpoint};
   \node (n) at (0, 3) [circle, fill=yellow] {}; \node [right=0 of n, anchor=west] {Target};

   \path (n) ++(0, 1) node (n) {}; \node [right=0 of n, anchor=west] {Trajectory};
   \draw [trajectory] (n) ++(-.2, 0) -- ++(.4, 0);
  \end{tikzpicture}
 \end{subfigure}
 \caption{Overview of the tasks used for zero-shot transfer evaluation. (a)-(e) are path following tasks (pathing) where the robot, starting on the left, has to go through all checkpoints. (f) requires sequentially collecting multiple spheres and bringing them to the target zone, on the right. (g) Avoid obstacles to reach the right-hand side target. (h) The robot must carry a box from left to right. (i) After first going forward towards the target parking spot, the robot must reverse back into it. In all cases, an \abcpg{} modulates a previously evolved CPG network with task-specific policies providing the $\alpha,\beta$ control parameters.}
 \label{fig:tasks}
\end{figure*}

\section{Zero-shot transfer}
\label{sec:transfer}

To demonstrate the versatility of the \abcpg{} controller, we subject evolved morphologies and controllers to a range of tasks.
This set is taken from a broad literature survey to represent many use cases as illustrated in \autoref{fig:tasks}.

\begin{table*}[t]
 \centering
 \caption{Overview of the scoring methodology, failure conditions and policy implementation for the various tasks.}
 \label{tab:tasks}
 \begin{tabular}{llll}
 \toprule
  Task & Score & Failure & Policy \\
 \midrule
  Shuttlerun & \multirow{4}{*}{Remaining time}
             & \multirow{4}{*}{Goal not reached}
             & \multirow{3}{*}{Tracking next checkpoint}\\
  Circle & \\
  Figure-of-8 & \\
  Obstacles & & & Avoiding obstacles and aiming for target \\
  Fetch & Ratio of transported balls & First ball not transported & Tracking current ball \\
  Carrying & Carried distance & None & Reducing speed when box is unstable \\
  Parking & Target orientation match & Parking spot not reached & Tracking intermediate point then backing into the parking spot \\
 \bottomrule
 \end{tabular}
\end{table*}

\subsection{Task details}
\label{sec:tasks}

This happens without any adjustment to either component, besides wrapping the low-level CPG into the interface provided by the \abcpg{} and providing task-specific, morphology-agnostic high-level policies as summarised in \autoref{tab:tasks} and the following sections, with full details in \cite{GodinDubois2027za}.

\paragraph{Path following}
The first group of tasks (\autoref{fig:tasks:shuttlerun}-{\def\figureautorefname{\!\!}\autoref{fig:tasks:figure8-}}) requires the robot to follow arbitrary paths and is inspired by similar tasks used in drone evaluation \cite{Muff2026}.
In addition to forward locomotion, and speed, this evaluates a robot's capacity for rotation in both directions, especially for the figure-of-8.
The higher-level policy computes $\alpha$ as the angle between the robot's forward and target vectors, normalised by $\theta_{max} = 31.1$\textdegree{} (half the horizontal field of view of a Raspberry Pi camera) and clamped to $[-1,1]$.
The robot targets the next checkpoint along its path (depicted as a sphere in \autoref{fig:tasks:shuttlerun}) until it gets within 10 cm of it, at which point it switches to the next one in sequence.

Score is computed as $100 (1 - t/T)$, that is the relative amount of remaining time after the robot has successfully reached every checkpoint along the path.
The maximal allocated time is $T = 10$ minutes and once completed, at time $t$, an evaluation is stopped.
Failure to reach every checkpoint results in a score of $-\infty$.
This provides easily comparable values, within and across tasks, and all future results are reported on this scale.

\paragraph{Fetching}

As depicted in \autoref{fig:tasks:fetch}, the task requires a robot, starting on the left, to collect many spherical items randomly dispersed on the ground and bring each of them to the target location, on the right.
This evaluates the robot's controllability in repetitive and relatively fine-grained scenarios.
The higher-level policy computes $\alpha$ as before and behaves as a simple state-machine: it starts by targeting the current ball, then switches to the drop point.

Score is computed as the normalised number of collected balls, weighted by distance.
Each ball is placed at a random distance from the drop point, and five repetitions with shuffled orders are performed to rule out chance effects.
All individuals are evaluated on the same positions and sequences and we report the average, ignoring infinite values (where individuals fail to collect the first ball).
While numerically comparable to the path following score, this provides a measure of success rather than of speed.

\paragraph{Obstacles}

As a prerequisite to many activities, agents may be required to navigate cluttered environments with obstacles, as in \autoref{fig:tasks:obstacles}.
This task evaluates whether an evolved agent can be used in such a setting by testing its capacity to cross a large area (twice the size of any other task) while avoiding large walls.
To do so, the driving policy knows the direction and distance to every wall, in addition to its target destination, and is implemented as a simple state-machine which balances long-term target tracking and short-term wall avoidance.
As with the path-following tasks, score is a measure of speed with $-\infty$ indicating individuals that failed to reach the distant goal.

\paragraph{Carrying}

The penultimate task, illustrated in \autoref{fig:tasks:carrying}, involves carrying a box from one side of the area to the other.
Instead of speed, this evaluates the stability of a morphology-controller pair and tries to improve said stability through $\beta$-modulated feedback.
Formally, given $\vec r_{up}$ and $\vec b_{up}$ the upward vectors of the robot and box, respectively, the higher level policy sets $\beta$ inversely related to the angular distance between the two vectors.

The insight here is that if the box starts falling, as indicated by an increasing deviation, the robot should slow down to avoid dropping it.
Score is then computed as the distance the box was carried over, normalised and clipped to $[0,100]$ to avoid negative values when the box immediately falls backward.
Note that there are no explicit failure cases here, i.e. the robot will always be allocated a positive score.

\paragraph{Parking}

The last task is inspired by HighwayEnv \cite{Leurent2018}, a collection of environments for driving.
More specifically, we implement a version of the parking environment, displayed in \autoref{fig:tasks:parking}, where an agent, starting in the centre, has to neatly fit into one of eight parking slots, facing inward.
The challenging part of this task is that it requires backward locomotion, which the \abcpg{} can request by setting $-1 \leq \beta < 0$.

Individuals first aim for an intermediate target located slightly ahead of the parking slot, using the usual computations of $\alpha$.
Once they reach this midpoint, $\beta$ is switched from $+1$ (forward) to $-1$ (backward).
Unlike other tasks, score here depends on the agent's angular deviation $d_\theta$.

\subsection{Performance}

\begin{figure*}
\begin{minipage}[b]{.39\textwidth}
 \begin{subfigure}{\textwidth}
  \includegraphics[width=\textwidth, page=1]{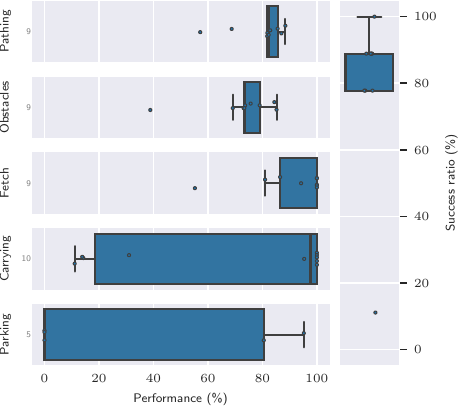}
  \caption{Zero-shot transfer performance}
  \label{fig:zero-shot:base}
 \end{subfigure}
\end{minipage}
\begin{minipage}[b]{.59\textwidth}
 \begin{subfigure}{.59\textwidth}
  \centering
  \includegraphics[width=.9\textwidth]{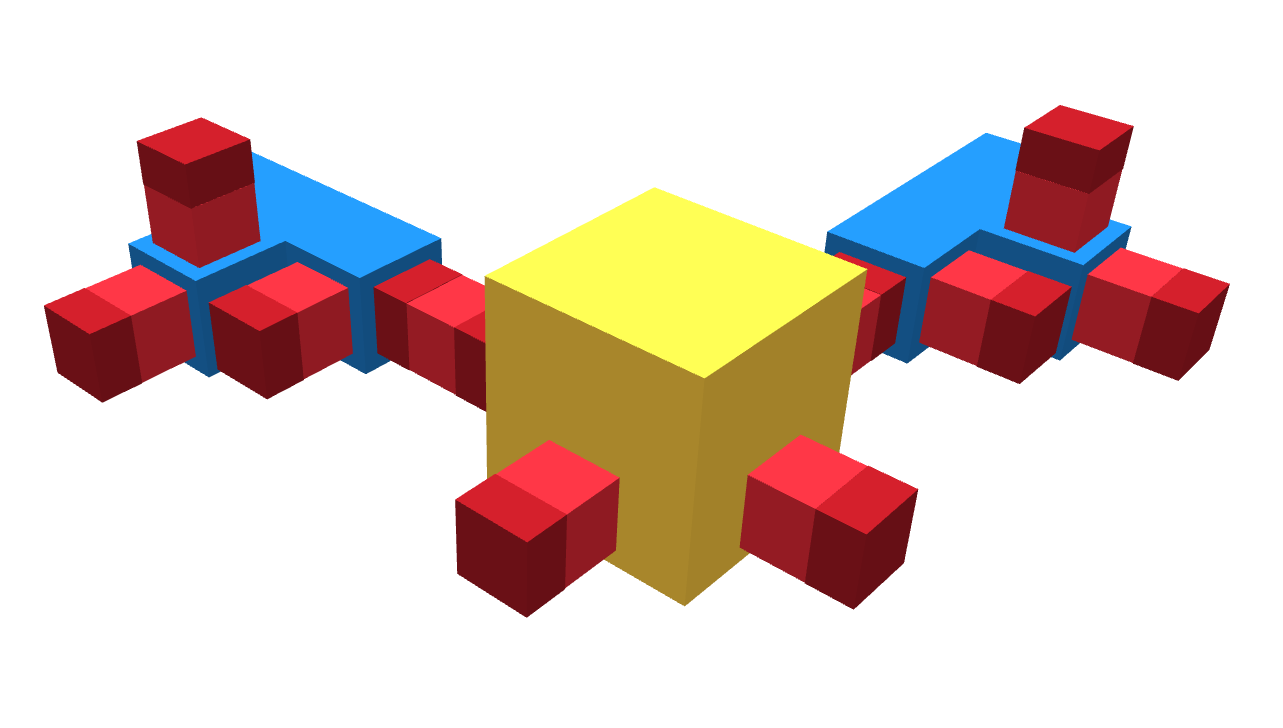}
  \caption{Morphology of best performing robot}
  \label{fig:snail:software}
 \end{subfigure}
 \begin{subfigure}{.39\textwidth}
  \centering
  \includegraphics[width=.9\textwidth]{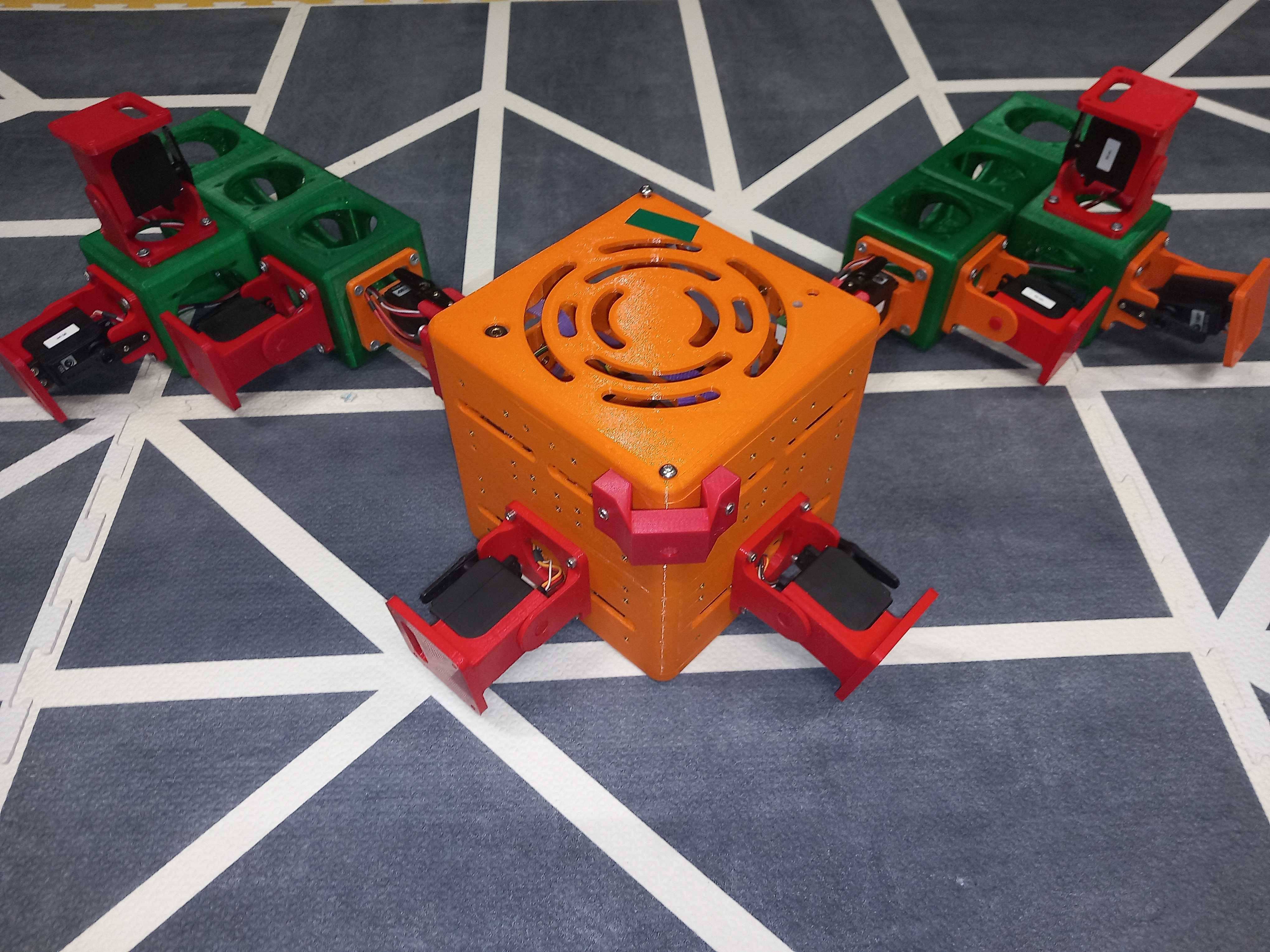}
  \caption{Hardware implementation}
  \label{fig:snail:hardware}
 \end{subfigure}
 \vspace{.5\baselineskip}

 \begin{subfigure}{\textwidth}
  \begin{tikzpicture}
   \tikzset{img/.style={inner sep=0pt, anchor=south, #1}}
   \begin{localtoimage}{annexes/results}{width=\textwidth, page=2}
    \foreach \t/\d/\c/\a in {
      0/207/red/+1, 15/315/red/-1, 25/330//-0.13,
      35/210//-0.16, 45/225//+0.31, 55/250//0.13
    } {
     \pgfmathsetmacro{\x}{2 * (\t / 60) - 1}
     \draw [gray, draw/.expanded=\c] (\x, -.6) -- ++(0, 1.25)
      node [img/.expanded={anchor=\d}] (img)
       {\includegraphics[width=1.45cm]{annexes/elb6/figure8/t\t}};

     \node at (img.north)
      [font=\tiny, scale=.75, fill=white, inner sep=1pt, anchor=south]
      {$\alpha = \a$};
    }
   \end{localtoimage}
  \end{tikzpicture}
  \caption{Actuator dynamics (positions) in figure-of-8 task}
 \end{subfigure}
\end{minipage}
 \caption{Overview of the zero-shot performance of \abcpg{} on our benchmark. Pathing denotes average performance on all path following tasks. (a) Most replicates (9 out of 10) succeed in all tasks, \emph{except} parking and, to an extent, \emph{carrying}. Successful runs are reported in grey near the y ticks. (b-c) Morphology of the overall best performing individual in software and hardware. (d) First 60 seconds, in the figure-of-8 task, showing how the \abcpg{} inhibits actuators on the left and right side (at times t=0 and t=15) to trigger left and right rotations, respectively. }
\end{figure*}

Following the joint optimisation of morphologies and controllers, we evaluated each resulting pair on all tasks in the previously introduced benchmark.
For the path following and obstacles tasks, performance is a measure of speed, with failure indicating that the agent did not reach the final position.
The remaining tasks are more varied with failures corresponding to not collecting the first ball (\emph{fetch}) or not reaching the target spot (\emph{parking}).
Furthermore, for \emph{carrying}, individuals never receive a negative score.
To provide a sensible overall performance metric, we label individuals scoring below 50\% as failures in the last three cases thereby denoting poor capacity to carry objects or properly park.
This is used when computing the overall success ratio, as summarised in \autoref{fig:zero-shot:base}.

There, one can see that most replicates lead to controllable agents, with 9 out of the 10 replicates successfully completing most tasks.
The \emph{pathing} and \emph{obstacles} tasks are most easily solved, only requiring a small fraction of the allocated time budget (20 and 30\%, respectively) while, in \emph{fetch}, most items are being brought to the drop-off point (80-100\%).

However, performance is considerably more variable on tasks that do not rely solely on forward locomotion.
As \emph{carrying} performance only relates to the distance the box has been carried, results show that individuals have a hard time completing the task: fewer than half the replicates (4) carry the box all the way to the target.
As the rewarded behaviour here relies on gait stability, in the sense of maintaining low forward and vertical acceleration, many individuals unsuccessfully apply a speed-focused, evolved behaviour.

A similar trend is visible in the \emph{parking} case, which also requires backward locomotion to emerge spontaneously as the opposite of forward locomotion.
As visible on the summary box plot, only half of the replicates actually reach the target location when requested to reverse towards it, sometimes moving forward or failing to move at all.
Of these five, most fail to actually reach the target orientation.

Nevertheless, most individuals successfully solve the benchmark, except for the harder \emph{parking} and \emph{carrying} tasks, and a single replicate comes out mostly unusable with only an 11\% success rate.

\section{Generalisation}
\label{sec:generalisation}

Considering how symmetrical individuals can be evolved to transfer to many tasks, once embedded in an \abcpg{} driven by task-specific higher-level policies, we now turn to the reasons for this success.

\subsection{Symmetry}

First, we consider the symmetrical component of our evolutionary process.
The decision to enforce it for both morphological (through tree mirroring) and behavioural (via weight sharing) was motivated by the definition of the \abcpg{} modulator which relies on actuators being either on the left or on the right.
However, the work that laid the basis for this modulator \cite{Lan2021} states that the approach works on ``arbitrary shapes''.
To test this assertion, we performed identical evolutions where we either enforced only morphological symmetry (\emph{body}) or no symmetry (\emph{none}), against the base condition (\emph{both}).
In the former case, we query, and later learn, all $n (n - 1) / 2$ parameters instead of mapping the $n^2/4$ subset.
In the latter case, we simply evolve a full morphological tree, instead of its right-hand side.

\begin{figure*}
 \def\h{6cm}
 \begin{subfigure}{.48\textwidth}
  \includegraphics[height=\h, page=3]{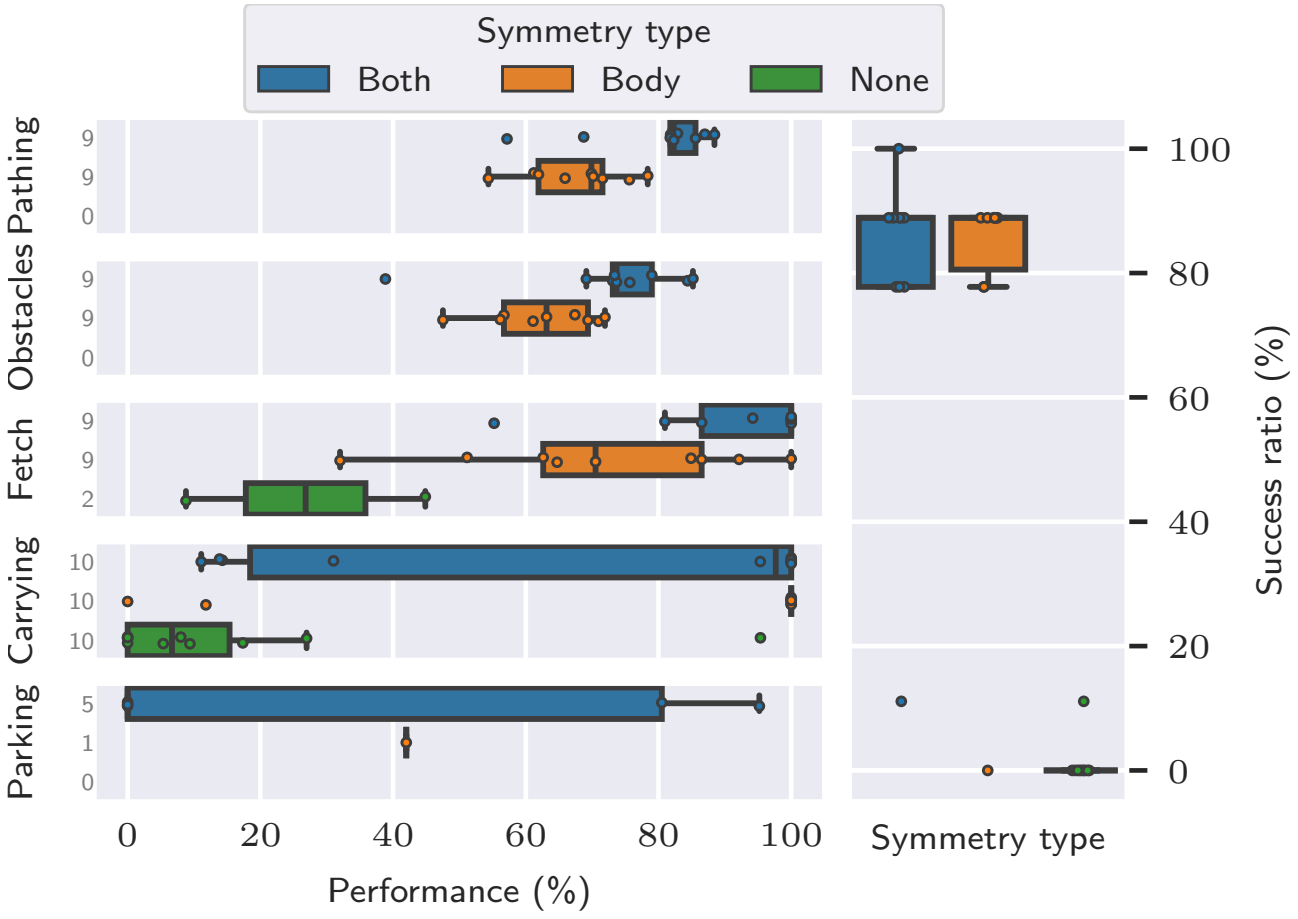}
  \caption{Symmetry ablation}
  \label{fig:ablation:symmetry}
 \end{subfigure}
 \hfill
 \begin{subfigure}{.48\textwidth}
  \includegraphics[height=\h, page=4]{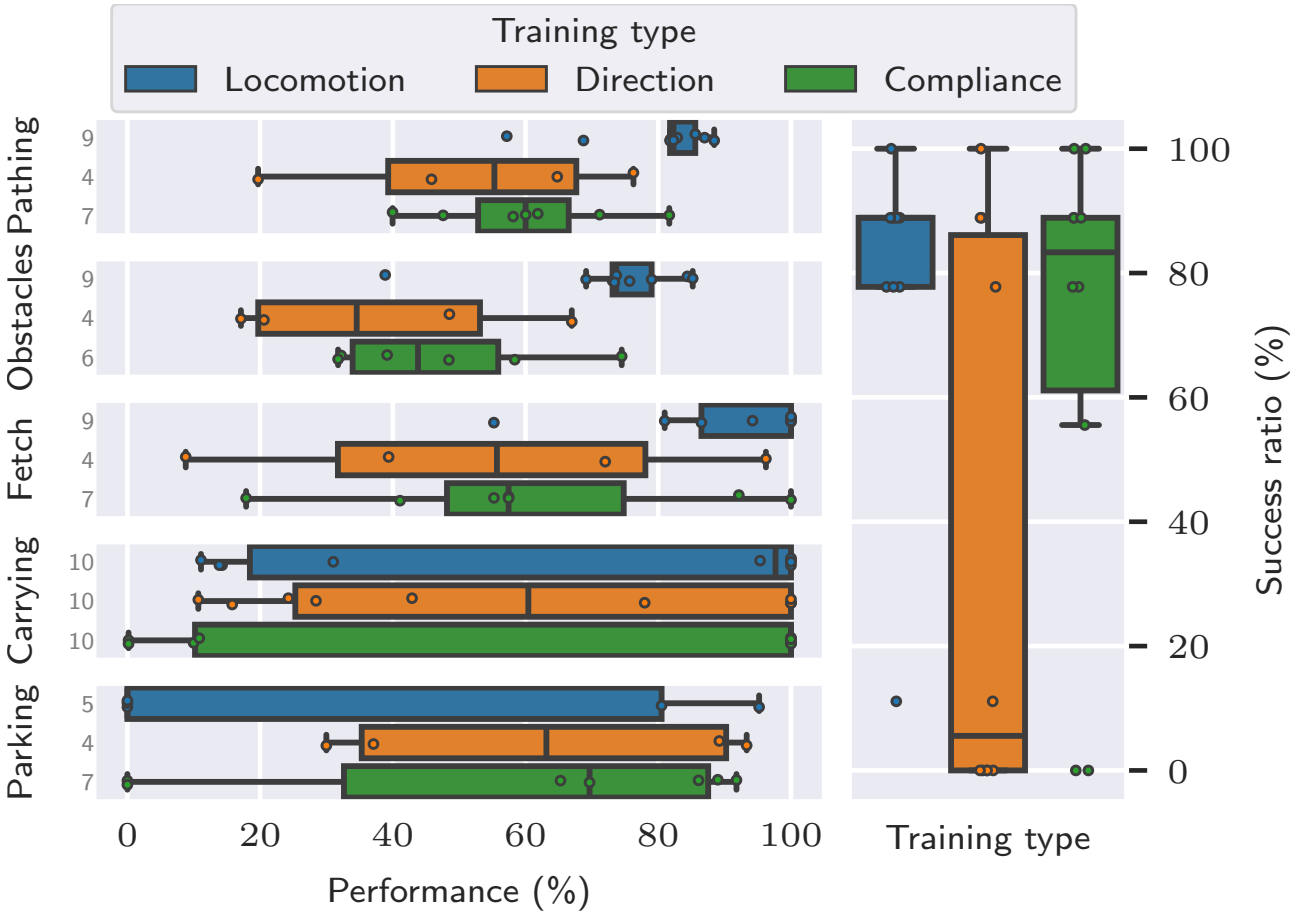}
  \caption{More complex training}
  \label{fig:ablation:training}
 \end{subfigure}
 \caption{Impact of symmetry and training type on many-task performance. (a) Morphological symmetry is a very important feature for controllability whereas behavioural symmetry is not as necessary. (b) Training solely on forward locomotion gives the best results at a fraction of the cost (50\% and 80\% for direction and compliance, respectively).}
\end{figure*}

As shown in \autoref{fig:ablation:symmetry}, both task-level and overall performance react differently to this ablation.
Removing behavioural symmetry has no statistically significant impact on overall success rates\footnote{both $\neq$ body, $p=1.0$; Mann-Whitney with Bonferroni correction}.
Task-specific scores are slightly lower, albeit non-significantly\footnote{for all pairs, p-values > 0.1 with same test and correction}, with the exception of carrying, which exhibited much lower variance.
Removing the morphological symmetry constraint, however, led to catastrophic generalisation failure with no replicate successfully completing \emph{pathing}, \emph{obstacles} and \emph{parking}.
In the remaining two tasks (\emph{fetch} and \emph{carrying}), which have more lenient success criteria, performance was positive but statistically lower (p < 0.001).

While theoretically unsurprising, this demonstrates that body-level symmetry is an important feature when attempting to leverage general control through \abcpg{}.
Individuals from the \emph{none} condition that manage to solve parts of the benchmark do so by evolving towards some form of imperfect symmetry with somewhat balanced left- and right-side limbs.

\subsection{Training type}

One could also wonder about the efficacy of using such a simple fitness function as forward velocity.
To evaluate whether our framework could benefit from a more targeted evolutionary pressure, we devised two additional fitness functions: \emph{direction} and \emph{compliance}.
The former behaves similarly to the baseline but rewards either forward locomotion ($\beta = +1$) or backward locomotion ($\beta = -1$).
The latter considers five targets 2 m away from the robot at angles $\theta \in \{-\pi/2, -\pi/4, 0, \pi/4, \pi/2\}$ and rewards approaching the specified target, with live tracking values provided through $\alpha$.
In both cases, the fitness returned to the algorithm is the average of unweighted values across all sub-evaluations.
Furthermore, as each sub-evaluation last for 10 s, these fitness functions require twice and five times as much computational power, respectively.

Overall trends, reported in \autoref{fig:ablation:training}, are similar to those of the previous ablation.
While computational costs increase, due to the multiplicity of sub-evaluations, the difference in overall performance is statistically \emph{insignificant}.
Task-level performance is conversely in favour of the simpler locomotion training with, at best, an insignificant difference compared with \emph{direction} or \emph{compliance}.
Likely due to the competing pressures brought by the former, many replicates even fail on the simplest of tasks such as \emph{pathing} or \emph{fetch}.
To a lesser extent this also applies to the \emph{compliance} condition which, instead of promoting target-following capabilities, falls short across most tasks except \emph{parking}.

\begin{figure}
 \centering
 \includegraphics[width=.4\textwidth, page=5]{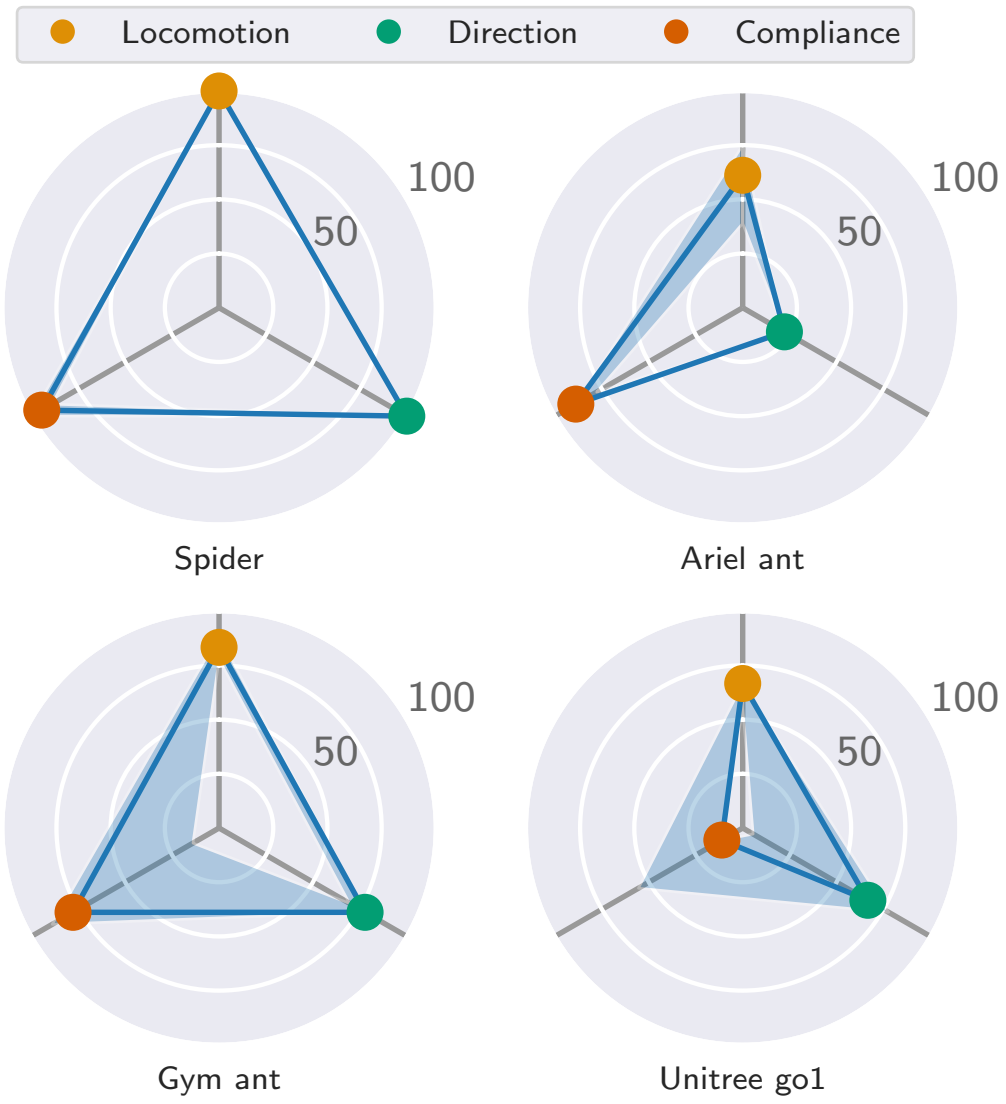}
 \caption{Impact of training type on fixed morphologies with shaded areas showing the interquartile range. Spider performs best, closely followed by compliance-trained Ariel ant. External morphologies (Gymnasium ant and Unitree Go1) successfully complete most of the benchmark with minor adaptations (see text) and variable sensitivity to training schemes.}
 \label{fig:fixed:software}
\end{figure}

\subsection{Fixed morphologies}

In addition to demonstrating the applicability of this hierarchical controller to evolved morphologies, we investigated its performance on fixed morphologies.
In the seminal paper \cite{Lan2021}, three such morphologies were used (gecko, spider and baby-a).
Here we consider the platform's ant (Ariel ant) and spider, although we set the latter's symmetrical axis to lie on the diagonal instead of the centre of a face.
Furthermore, to demonstrate wider applicability we include two external morphologies from the literature: the Gymnasium ant \cite{Towers2024} and Unitree Go1 quadruped \cite{UnitreeGo1}.

Here we evolve only the CPG controllers, through CMA-ES, and keep the higher-level policies identical to those introduced in \autoref{sec:tasks}.
Only the MuJoCo specifications themselves have been lightly altered to make them compatible with the framework.
The full details are available in the supplementary material \cite{GodinDubois2027za}; in brief, they mainly concern the Gymnasium ant and Unitree Go1.
In the former case, it involved replacing torque-based actuators with position-based equivalents, scaling the model to 30\% (for comparability) and ensuring symmetric joint axes.
In the latter case, in addition to adjustments for symmetry, we consider a version with strictly limited joint ranges: the thigh range (longitudinal shoulder rotation) was reduced from $[-0.686, 4.501]$ rad to $[-0.9, 0.9]$ and from $[-0.863, 0.863]$ to $[0.7, 0.8]$ for abduction (lateral shoulder rotation).
We also introduced a ``healthy z range'' during evaluations, in a similar manner to Gymnasium standards, to prevent robots from falling on their back or jumping to implausible heights.
This was set to $[6, 30]$ and $[0, 50]$ centimetres for the Gymnasium ant and Unitree Go1, respectively.

\autoref{fig:fixed:software} summarises the global success rates of all four fixed morphologies on the benchmark.
There, one can see that morphological intelligence plays a strong role in general performance as the traditional ``spider'' (four legs with two hinges each) clearly outperforms the ``ant'' (six single-hinge legs attached to a central spine), especially on \emph{parking}.
Additionally, while the spider performs equally well on all training schemes, the ant's performance varies strikingly.
Similarly, the Gymnasium ant performs worse overall but still completes most tasks, with the exception of \emph{parking}.
Furthermore, it exhibits low sensitivity to training schemes, except for a higher variance in compliance-trained replicates.
In contrast, the altered Unitree Go1 succeeds in 75\% of the tasks with a stark bias against compliance training.

\begin{figure}
 \centering
 \begin{subfigure}{.44\linewidth}
  \includegraphics[width=\linewidth]{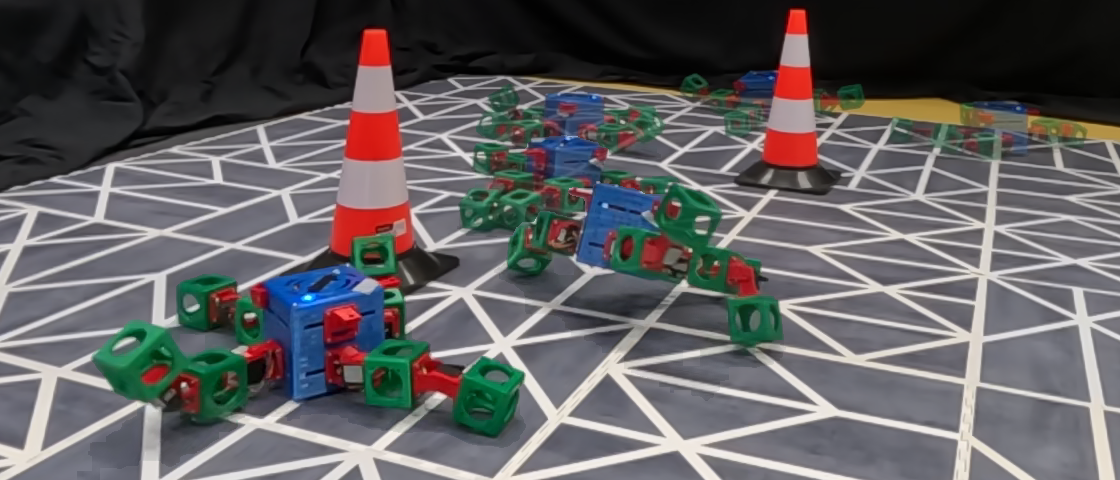}
  \caption{Spider robot and ...}
  \label{fig:hardware:kilo:slalom}
 \end{subfigure}
 \begin{subfigure}{.54\linewidth}
  \includegraphics[width=\linewidth]{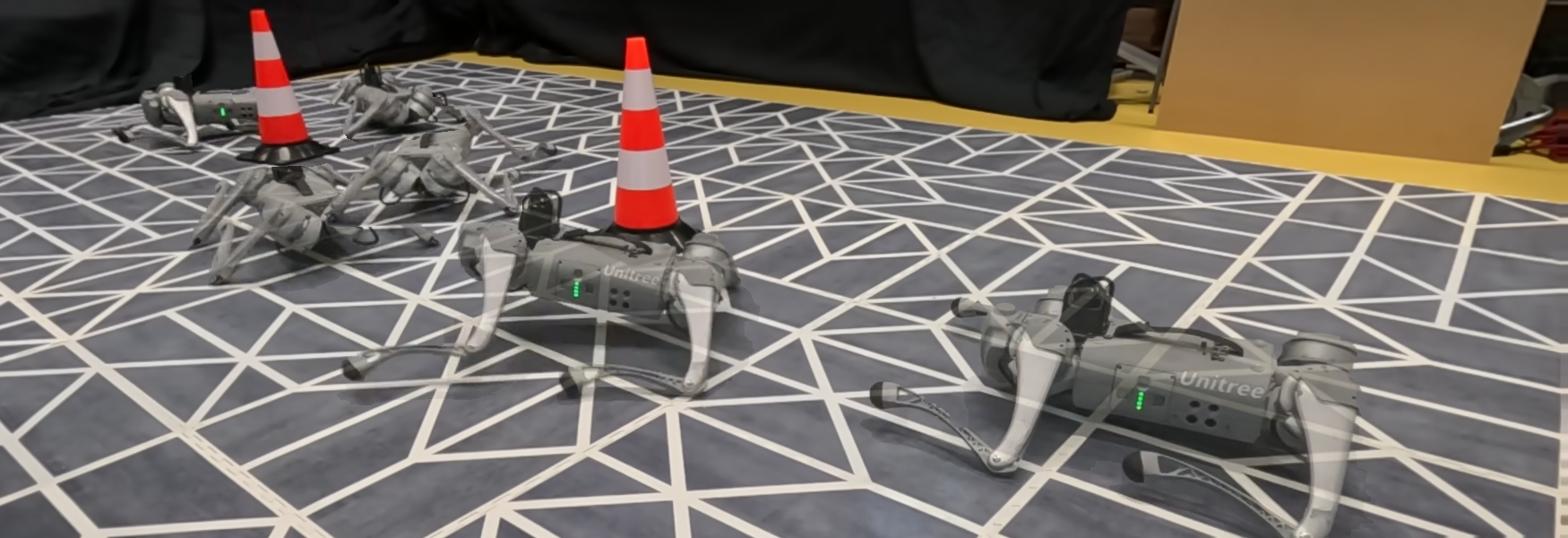}
  \caption{Unitree Go1 in figure-of-8 task}
  \label{fig:hardware:richard:slalom}
 \end{subfigure}
 \begin{subfigure}{\linewidth}
  \tikzset{arrow/.style={thick, green, ->, >=stealth'}}
  \def\rotl{\draw [arrow] (0, .7)
    arc [start angle=-80, end angle=260, x radius=.5, y radius=.1];}
  \def\rotr{\draw [arrow, <-] (0, .7)
    arc [start angle=-80, end angle=260, x radius=.5, y radius=.1];}
  \def\fwd{\draw [arrow] (+.5, .8) -- (-.5, .8);}
  \def\bck{\draw [arrow] (-.5, .8) -- (+.5, .8);}
  \noindent
  \foreach \i/\act in {0/\fwd,2/\fwd,4/\rotl,6/\rotl,8/\rotl,10/\rotr,12/\rotl,14/\bck} {%
   \begin{tikzpicture}%
    \begin{localtoimage}{annexes/hardware/kilo-football/t\i}{width=.23\linewidth}%
     \act%
    \end{localtoimage}%
   \end{tikzpicture}%
   \ifnum\i=6 \par\medskip\noindent
   \else\ifnum\i=14 \else\hfill\fi\fi
  }
  \caption{Spider robot in fetch task (autonomous control)}
  \label{fig:hardware:kilo:football}
 \end{subfigure}

 \caption{Hardware validation with fixed morphologies. (a,c) A spider morphology replicating variations of the benchmark tasks with both human-mediated and autonomous control. (b) Same figure-of-8 task on a different hardware platform (Unitree Go1). Full videos are available at \anonymise{\url{https://youtube.com/playlist?list=PLFecmHR3OWJk&si=cBCcZIY6cf7_4wp2}}.}
\end{figure}

\section{Hardware validation}
\label{sec:hardware}

All experiments thus far have been performed solely in simulated environments with perfect knowledge.
In this section, we provide qualitative evidence of how our hierarchical control architecture handles transfers to the real world.
To this end, we consider both manual and autonomous control.

\subsection{Manual control}

We delegate the computation of the $\alpha, \beta$ control parameters to a human operator, through a gamepad controller, as illustrated in \autoref{fig:hardware:kilo:slalom}.
There, a CPG controller, evolved via CMA-ES, is directly modulated by the output of the left joystick ($\alpha$) and the difference between the triggers ($\beta$).
This allows a human operator to intuitively control a complex, arbitrary morphology by mapping its n-dimensional control space to a simple 2D interface, as in popular video games.
The timeline shows the Spider morphology performing a replication of the figure-of-8 task with dynamics similar to those in simulation, i.e. actuators being laterally inhibited whenever rotation is required.
As a bonus, the human operator can also use rotational instructions to compensate for drift resulting from the reality gap, transforming poorly transferred controllers into merely uncooperative ones.

Furthermore, as the architecture is not platform-specific, we replicated the same task with the Unitree Go1 morphology (\autoref{fig:hardware:richard:slalom}).
Given the adjustments made to its angular ranges, the gait is closer to frog-hopping than to alternating footsteps.
However, this does not prevent it from successfully completing the task, with a smaller reality gap than ARIEL robots, thanks to its more reliable hardware.

\subsection{Autonomous control}

To replicate conditions more similar to those of the benchmark tasks, we define a visual high-level controller capable of tracking an orange ball in a semi-cluttered environment.
Succinctly, this controller performs HSV conversion of the RGB image captured by a Raspberry camera followed by histogram equalisation and filtering around a target colour.
It then tags candidate regions and returns the highest-scoring one in terms of sphericity and fullness while accounting for partial occlusion and off-frame portions.
By normalising its horizontal coordinate into $[-1,1]$, the controller derives the $\alpha$ parameter used to steer the robot towards the most ball-like object in its field of view.
When no valid objects are in sight, it keeps the previous value by default, with periodic resets to $\{-1,+1\}$, depending on the current value of $\alpha$.
This forces the robot to rotate until it can again acquire the targeted ball.

With such a simple controller (fewer than 200 lines of code, also available in \cite{GodinDubois2027za}), an arbitrary ARIEL robot is capable of actively tracking a moving target.
A truncated rollout is provided in \autoref{fig:hardware:kilo:football}, demonstrating how the robot engages with a human in an interactive "football" game.

\section{Conclusion}
\label{sec:conclusion}

In this work, we set out to challenge the single-task nature of many studies with evolved morphologies.
To do so, we introduced an \abcpg{} controller, a hierarchical architecture composed of an evolved open-loop low-level controller, a higher-level task-specific policy and a two-parameter interface layer.
To demonstrate its versatility, we designed nine benchmark tasks encompassing path following, obstacle avoidance, object tracking and carrying as well as parking.

In addition to evolved morphologies solving many of these tasks, we also report on its applicability to fixed morphologies (with only controller optimisation), both within the ARIEL framework and from the broader literature.
Hardware experiments, with partial observability, imperfect sensors and unreliable actuators further demonstrated the viability of the approach both in terms of autonomous operation and human controllability.

As a direct extension to this work, the various hand-designed and task-specific high-level policies could be replaced by more general approaches, including using Convolutional Neural Networks for vision, Deep Reinforcement Learning for planning, or hybrid stacks up to and including Large Language Models for interaction.

\section*{Acknowledgement}

\anonymise[\vspace{4\baselineskip}]{
This research was funded by the \href{https://hybrid-intelligence-centre.nl}{Hybrid Intelligence centre}, a 10-year programme funded by the Dutch Ministry of Education, Culture and Science through the Netherlands Organisation for Scientific Research, grant number 024.004.022.
}

\bibliographystyle{IEEEtran}
\bibliography{IEEEabrv,references}

\end{document}